%% file: mainarxiv.tex
\documentclass[10pt,twocolumn,letterpaper]{article}

\usepackage[pagenumbers]{cvpr} 

\input{preamble}

\definecolor{cvprblue}{rgb}{0.21,0.49,0.74}
\usepackage[pagebackref,breaklinks,colorlinks,allcolors=cvprblue]{hyperref}

\usepackage{xspace}
\usepackage{algorithm}
\usepackage{algpseudocode}
\usepackage{amsmath,amssymb}
\usepackage{xcolor}
\definecolor{revisionblue}{RGB}{0,90,180}

\def\confName{CVPR}
\def\confYear{2027}

\title{Learning Where to Look: Privileged Observation-Goal Distillation for Active VLA Manipulation}

\hypersetup{
  pdftitle={Learning Where to Look: Privileged Observation-Goal Distillation for Active VLA Manipulation},
  pdfauthor={Jingzhou You, Cong Wan, Renbin Zhu, SongLin Dong, Zeyu Guo, Zeyang Zhao, Zhiheng Ma, Xinyuan Chang, Lin Peng, Jizhou Han, Qiang Wang, Chenfei Xu, Yihong Gong}
}

\newcommand{\aff}[1]{\textsuperscript{#1}}
\newcommand{\authsep}{\hspace{1.1em}}

\author{%
  \renewcommand{\arraystretch}{1.15}%
  Jingzhou You\aff{1}\authsep
  Cong Wan\aff{1}\authsep
  Renbin Zhu\aff{2}\authsep
  SongLin Dong\aff{2,\textdagger}\authsep
  Zeyu Guo\aff{1}\\
  Zeyang Zhao\aff{1}\authsep
  Zhiheng Ma\aff{2,3}\authsep
  Xinyuan Chang\aff{3}\authsep
  Lin Peng\aff{1}\\
  Jizhou Han\aff{1}\authsep
  Qiang Wang\aff{1}\authsep
  Chenfei Xu\aff{1}\authsep
  Yihong Gong\aff{1}\\[0.9em]
$^{1}$Xi'an Jiaotong University \quad
  $^{2}$Shenzhen University of Advanced Technology \quad
  $^{3}$Primotion \quad\\
  {\small
    \aff{\textdagger}Corresponding author
  }\\[0.75em]
}
\begin{document}

\maketitle
\input{sec/0_abstract}

\input{sec/1_intro}

\input{sec/2_relativework}

\input{sec/3_method}

\input{sec/4_experiment}
\input{sec/5_conclusion}
{
    \small
    \bibliographystyle{ieeenat_fullname}
    \bibliography{main}
}

\input{sec/X_suppl}

\end{document}

%% file: preamble.tex
\usepackage{multirow}



%% file: sec/0_abstract.tex
\begin{abstract}
Existing vision-language-action (VLA) policies primarily rely on passive visual observations, which may lack the evidence required for manipulation when targets are occluded or outside the field of view. We propose Privileged Observation-Goal Distillation (POGD), a framework that equips pretrained VLA policies with active wrist-camera viewpoint adjustment. During training, a teacher uses privileged RGB-D and geometric information to predict observation goals, while a student learns to infer these goals from wrist images, proprioception, and motion history through demonstration supervision and goal-level distillation. The student learns where to look rather than imitating teacher actions: predicted goals guide short-horizon viewpoint adjustments, while a separate manipulation branch learns task execution from demonstrations. By transferring privileged perception into deployable active observation, POGD acquires task-relevant visual evidence in a closed loop before manipulation, without additional cameras or privileged inputs at deployment. Across four RoboTwin scenarios, POGD improves average task success from 24.50\% to 42.25\% over fine-tuned $\pi_{0.5}$. Controlled experiments show that privileged information improves goal prediction and task performance beyond non-privileged teacher supervision. Real-world experiments further validate the framework in deep-container retrieval and out-of-view grasping.
\end{abstract}

%% file: sec/1_intro.tex
\section{Introduction}
\label{sec:introduction}



In robotic manipulation, a physically reachable object may remain invisible from the robot’s current viewpoint. Retrieving an object from a cabinet or grasping a target behind an obstacle therefore requires acquiring visual evidence before manipulation. This challenge is particularly relevant to vision-language-action (VLA) policies: although they can learn diverse manipulation behaviors, their initial observations may lack sufficient information to determine effective actions. Robots must therefore learn not only how to act, but also where to look.

Many VLA policies learn a passive mapping from available observations and language instructions to manipulation actions, without explicitly modeling how to acquire missing visual information~\cite{black2025pi05,kim2024openvla}. Under occlusion or limited fields of view, this can lead to premature grasping or ineffective movements. External or actuated head-mounted cameras provide complementary observations but introduce additional hardware and data collection costs~\cite{xiong2025via,wang2025observe}. This raises a central question: \emph{can a pretrained VLA policy actively adjust its existing wrist-camera viewpoints to acquire task-relevant visual information and improve manipulation under partial observability, without additional sensing hardware at deployment?}

\begin{figure*}
    \centering
    \includegraphics[width=1\linewidth]{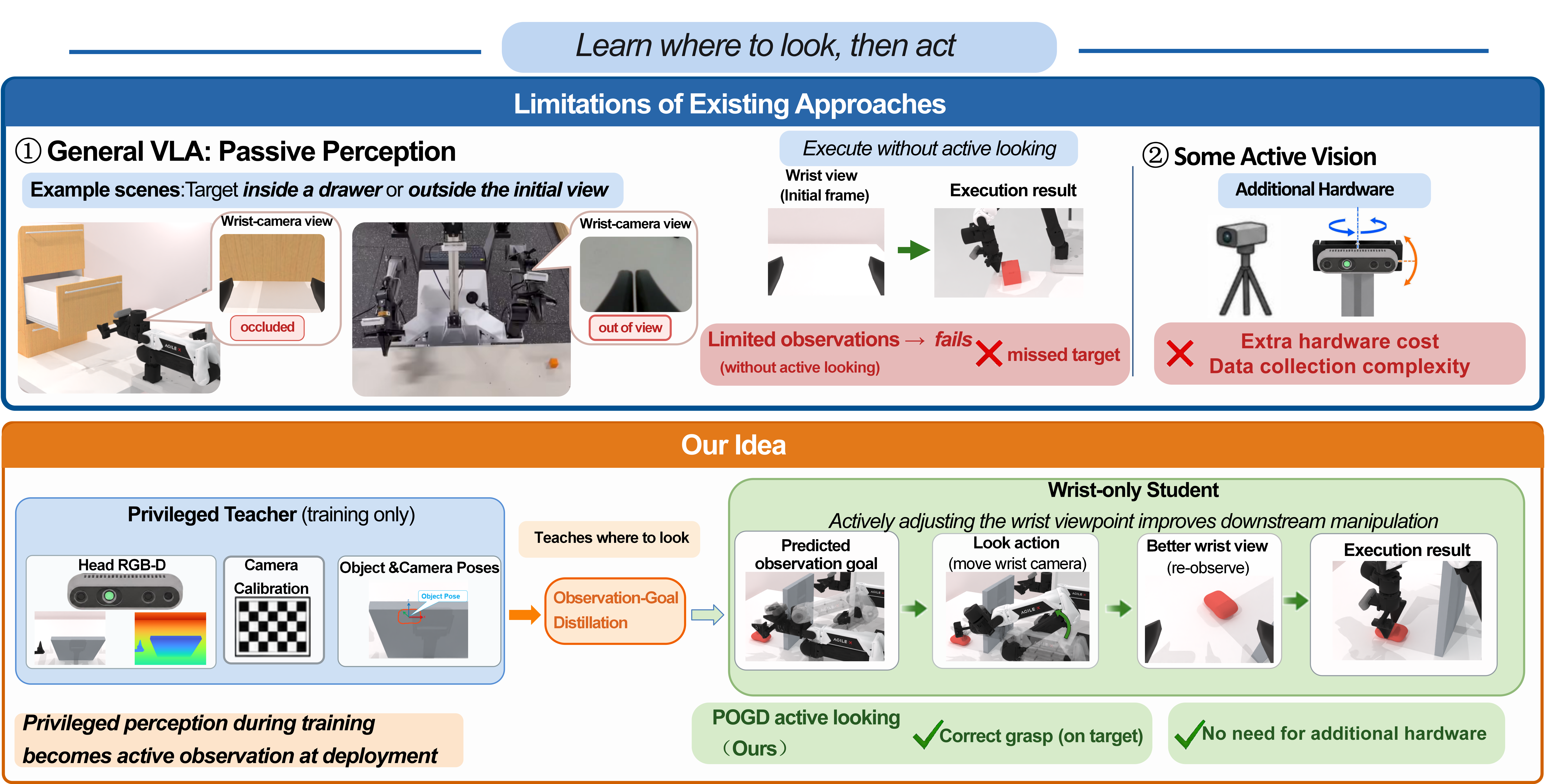}
    \caption{\textbf{Motivation and overview of POGD.} General-purpose VLA policies rely primarily on passive observations and may fail when targets are occluded or outside the initial field of view, while some active-vision approaches require additional sensing hardware. POGD distills observation-goal predictions from a privileged teacher into a wrist-only student, enabling closed-loop viewpoint adjustment before manipulation without additional cameras or privileged inputs at deployment.}
    \label{fig:placeholder}
\end{figure*}



To achieve this goal, we consider exploiting richer scene observations and geometric information available during training to provide spatial guidance for wrist-camera viewpoint adjustment. These training-only inputs serve as privileged supervision for learning useful observation poses without additional sensing requirements at deployment. Motivated by this insight, we propose Privileged Observation-Goal Distillation (POGD), which transfers observation-goal predictions from a privileged teacher to a wrist-only student policy. Observation goals represent end-effector poses corresponding to useful wrist-camera viewpoints, providing explicit spatial targets for viewpoint adjustment. The student thus learns where to look and progressively refines its viewpoint through visual feedback, while a separate manipulation branch learns task actions from demonstrations.

During training, the teacher predicts observation goals from head-camera RGB-D observations, camera calibration, and simulator geometry. The student predicts the same goals from wrist images, proprioception, and motion history, guided by both demonstration supervision and teacher–student distillation. A goal-conditioned observation branch generates short-horizon viewpoint adjustments, while a separate $\pi_{0.5}$ manipulation expert learns task actions from demonstrations~\cite{black2025pi05}. At deployment, the teacher is removed, and the student refines its observation goal and viewpoint through closed-loop feedback. Once the predicted goal residual meets the arrival criterion, the policy transitions to manipulation without returning to the observation phase.

To support active observation learning and evaluation under partial observability, we establish a wrist-only bimanual manipulation benchmark in RoboTwin 2.0~\cite{chen2025robotwin2}, comprising 1,400 demonstrations across four scenarios: cabinet retrieval, behind-barrier grasping, deep-container retrieval, and out-of-view grasping. The benchmark jointly evaluates observation quality, observation time, and task success to assess the benefits of active observation for downstream manipulation. Across these simulation scenarios, POGD improves average task success from 24.50\% to 42.25\% over fine-tuned $\pi_{0.5}$. Controlled experiments further demonstrate that privileged observation-goal distillation improves student goal prediction and task performance. Ablations, spatial perturbation tests, and phase-transition analyses examine the contributions of key components, robustness to unseen spatial configurations, and performance limitations during observation and manipulation. Finally, real-world experiments on deep-container retrieval and out-of-view grasping validate the framework’s deployment performance following adaptation with real-world demonstrations.

Our main contributions are threefold:

\begin{itemize}

    \item \textbf{Privileged observation-goal distillation for active VLA manipulation.} We propose POGD, which distills observation-goal predictions informed by privileged visual and geometric information into a wrist-only student policy. This equips a pretrained VLA policy with closed-loop viewpoint adjustment to acquire task-relevant visual information, without additional cameras or privileged inputs at deployment.

    \item \textbf{A RoboTwin benchmark for wrist-only active observation in bimanual manipulation.}
   We establish four partially observable scenarios with 1,400 demonstrations and jointly evaluate observation quality, observation time, and task success, providing a unified setting for studying active observation and its contribution to downstream manipulation.

    \item \textbf{Evaluation in simulation and on physical robots. }
Controlled experiments assess the contributions of privileged information and goal-level distillation, complemented by component ablations, spatial perturbation tests, and phase-transition analyses. Real-world experiments further validate deployment performance following adaptation with real-world demonstrations.

\end{itemize}

%% file: sec/2_relativework.tex
\section{Related Work}
\label{sec:related_work}

\noindent\textbf{Vision-language-action policies.}
Vision-language-action (VLA) models leverage pretrained visual and linguistic representations to generate robot actions conditioned on multimodal observations and task instructions. RT-2~\cite{brohan2023rt2} pioneered the adaptation of vision-language models to robotic control, while OpenVLA~\cite{kim2024openvla} demonstrated the effectiveness of large-scale robot pretraining and adaptation across diverse tasks and embodiments. GR00T N1~\cite{nvidia2025gr00tn1} introduced a dual-system architecture for generalist robotic manipulation, while the $\pi_0$ family combines pretrained vision-language representations with flow-based action generation, with $\pi_{0.5}$ further improving task and environment generalization~\cite{black2024pi0,black2025pi05}. 

\noindent\textbf{Active perception for robotic manipulation.}
Active perception has been explored through camera repositioning, viewpoint optimization, and joint observation--action learning~\cite{bajcsy2018revisiting,wang2026obact,
wang2026see2act,qin2026viewpoint,
yi2026maeselect,chuang2025avaloha}. Observe Then Act combines next-best-view selection with downstream manipulation using a movable third-person camera~\cite{wang2025observe}. Vision in Action (ViA) learns search, tracking, and fixation behaviors from human demonstrations with an actuated robotic neck~\cite{xiong2025via}.  More recent VLA approaches, including ActiveVLA and SaPaVe, explicitly incorporate active perception and camera control~\cite{liu2026activevla,liu2026sapave}; TAVIS \cite{spigler2026tavis} introduces
wrist-camera active-vision tasks and imitation learning baselines for partially observable manipulation. These studies motivate active observation as part of manipulation. 

\noindent\textbf{Learning with privileged information.}
Prior work improves visual policies through
asymmetric training and privileged distillation
\cite{pinto2018asymmetric,srinivasan2025acgd,
acar2024multicamera,messikommer2025student}.
Unlike approaches that transfer action policies,
POGD distills observation goals for wrist-only
viewpoint adjustment.

\noindent\textbf{Simulation-generated manipulation data and benchmarks.}
Simulation provides a scalable and reproducible foundation for robot learning and evaluation. MimicGen~\cite{mandlekar2023mimicgen} synthesizes diverse manipulation demonstrations from a small number of human demonstrations, while RoboCasa~\cite{nasiriany2024robocasa} introduces realistic household environments and tasks for generalist robot learning. RoboTwin 2.0~\cite{chen2025robotwin2} further supports large-scale bimanual manipulation data generation and evaluation with structured domain randomization.

%% file: sec/3_method.tex
\section{Method}
\label{sec:method}

\subsection{Formulation and Framework Overview}
\label{sec:method_overview}

We study robotic manipulation under partial observability, where task-relevant information may be missing from the initial wrist-camera observations due to occlusion or limited fields of view. To address this challenge, we decompose policy execution into two sequential phases: \emph{active observation} and \emph{task manipulation}. The robot first adjusts its wrist-mounted camera to acquire task-relevant visual information and subsequently performs manipulation using the updated observations.

At time step $t$, the deployment observation is
\begin{equation}
    o_t=(I_t^L,I_t^R,p_t,\ell),
\end{equation}
where $I_t^L$ and $I_t^R$ are the left- and right-wrist RGB images, $p_t\in\mathbb{R}^{28}$ is the proprioceptive state containing joint, gripper, and end-effector pose information, and $\ell$ denotes the language instruction.

During training, we additionally access privileged information
$z_t=(I_t^H,D_t^H,K_t,T_t^{WH},\xi_t^O,\xi_t^C)$,
comprising head-camera RGB-D observations, camera calibration, and the 7D poses of the inspected object and selected wrist camera.

\begin{figure*}
    \centering
    \includegraphics[width=1.02\linewidth]{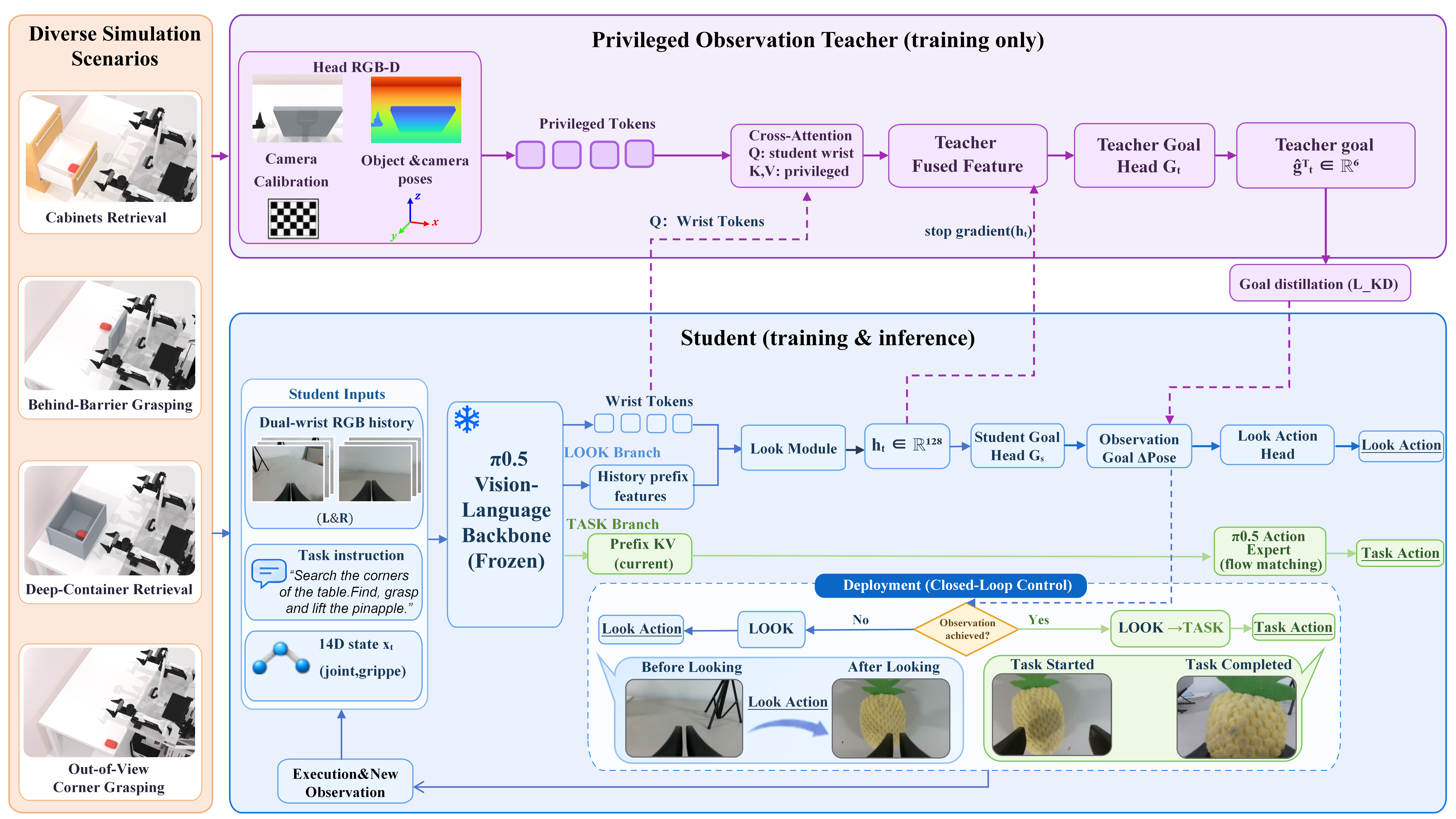}
    \caption{Overview of the POGD framework.
During training, a privileged RGB-D teacher predicts observation goals using head-camera observations and geometric information, providing goal-level supervision to the wrist-only student.
The student predicts observation goals and short-horizon viewpoint adjustments from wrist observations and motion history, while a separate $\pi_{0.5}$ action expert handles manipulation.
At deployment, the teacher is removed, and the robot transitions from active observation (LOOK) to manipulation (TASK) based on the predicted observation-goal residual.}
    \label{fig:framework}
\end{figure*}

As shown in Fig.~\ref{fig:framework}, POGD
comprises a frozen $\pi_{0.5}$ visual-language
backbone, a wrist-only observation student,
a privileged observation teacher, and a
manipulation expert. The teacher distills
observation goals to the student, which
predicts short-horizon viewpoint adjustments.
A separate expert learns manipulation actions.
Only the student and manipulation expert are
retained at deployment.
\subsection{Student Visual-Language Encoding and Temporal Features}
\label{sec:student_encoding}

We adopt the pretrained SigLIP\cite{zhai2023siglip}--PaliGemma\cite{beyer2024paligemma} backbone of $\pi_{0.5}$ as a shared visual-language encoder and freeze its parameters throughout training. The backbone processes dual-wrist RGB observations, language instructions, and a serialized 14D robot state containing joint positions and gripper states. The full 28D proprioceptive state is separately provided to the observation branch.

For a history window of length $H=4$, the backbone produces historical prefix features $f_\tau$, current wrist-visual tokens $V_t$, and the current prefix key-value cache $\mathcal{K}_t$. Each wrist view is spatially pooled into a $4\times4$ grid, yielding 32 visual tokens in total.

To capture temporal context and execution feedback, we combine the historical prefix features with proprioception, motion history, and the selected observation-arm identity:
\begin{equation}
\begin{aligned}
e_\tau &=
A_{\mathrm{look}}(f_\tau)
+E_p([p_\tau,m_\tau])
+E_b(b),\\
h_t &=
\operatorname{GRU}(e_{t-H+1:t})_{\mathrm{last}}
+\operatorname{Mean}(W_VV_t),
\end{aligned}
\label{eq:student_history}
\end{equation}
where $m_\tau\in\mathbb{R}^{7}$ describes the observed end-effector motion and gripper state, and $b\in\{L,R\}$ identifies the observation arm. Here, $A_{\mathrm{look}}$ denotes a learnable Look Adapter, $E_p$ is a proprioception-motion encoder, and $E_b$ is an arm embedding.

The resulting feature $h_t\in\mathbb{R}^{128}$ integrates current visual evidence, recent observations, and actual motion feedback, providing a history-aware representation for active viewpoint adjustment.

\subsection{Observation-Goal and Short-Horizon Action Prediction}
\label{sec:observation_policy}

Rather than directly predicting a long observation trajectory, the student explicitly estimates a target observation pose and generates short-horizon actions to approach it.

Given the history-aware representation $h_t$, the student goal head predicts a normalized 6D observation-goal residual, while the look-action head predicts the next end-effector displacement conditioned on this goal:
\begin{equation}
\begin{aligned}
\tilde g_t^S &= G_S(h_t),\\
\hat g_t^S &= S\tilde g_t^S,\\
\hat a_t^{\mathrm{look}}
&=S A_L([h_t,\tilde g_t^S]),
\end{aligned}
\label{eq:student_observation}
\end{equation}
where $G_S$ and $A_L$ denote the student goal and short-horizon action heads, respectively, and $S=\operatorname{diag}(s_p I_3,s_r I_3)$ scales the translational and rotational components.

The predicted observation goal $\hat g_t^S\in\mathbb{R}^{6}$ represents the relative pose displacement from the current end effector to the desired observation pose, consisting of world-frame translation and an axis-angle rotation vector. In contrast, $\hat a_t^{\mathrm{look}}\in\mathbb{R}^{6}$ specifies the next executable viewpoint adjustment.

During LOOK execution, the predicted motion is bounded by translation and rotation limits while maintaining the gripper state. After each short action, the student updates its observation history and recomputes both predictions. This goal-conditioned formulation separates \emph{where to look} from \emph{how to move}, enabling closed-loop refinement of the observation viewpoint.

\subsection{Privileged RGB-D Observation Teacher}
\label{sec:privileged_teacher}

To provide spatially informed supervision, we introduce a privileged teacher that exploits head-camera RGB-D observations and geometric information available only during training.

The head RGB image is encoded into 16 spatial tokens arranged on a $4\times4$ grid. Using depth and camera calibration, image pixels are back-projected into the world frame, and aggregated 3D coordinates are incorporated through spatial positional encodings. In addition, the 7D poses of the inspected object and selected wrist camera are projected into two geometry tokens. Together, these representations form 18 privileged tokens:
\begin{equation}
Z_t=
[z_t^O,z_t^C,
z_{t,1}^{\mathrm{rgbd}},\ldots,
z_{t,16}^{\mathrm{rgbd}}]
\in\mathbb{R}^{18\times128}.
\label{eq:teacher_tokens}
\end{equation}

The teacher uses the student's detached wrist-visual features as queries and privileged tokens as keys and values. The resulting spatial representation is computed as
\begin{equation}
\bar h_t^T=
\operatorname{Mean}\left[
\operatorname{LN}
\left(
Q_t+\operatorname{CrossAttn}(Q_t,Z_t,Z_t)
\right)\right],
\label{eq:teacher_attention}
\end{equation}
where $Q_t=\operatorname{sg}(W_VV_t)$ and $\operatorname{sg}(\cdot)$ denotes stop-gradient.

The teacher observation-goal prediction is then
\begin{equation}
\hat g_t^T=
S G_T([\bar h_t^T,\operatorname{sg}(h_t)]),
\label{eq:teacher_goal}
\end{equation}
where $G_T$ is the teacher goal head. The teacher predicts the same 6D observation-goal residual as the student. Goal-level distillation
helps the student learn spatially informed
observation behaviors from the visual, temporal,
and proprioceptive cues available at deployment.

Importantly, privileged information is never supplied to the student's visual-language prefix or manipulation action expert. The teacher supervises \emph{where to observe}, rather than directly predicting or distilling manipulation actions.

\subsection{$\pi_{0.5}$ Manipulation Action Expert}

For manipulation, we retain the
$\pi_{0.5}$~\cite{black2025pi05}
flow-based action expert based on flow
matching~\cite{lipman2023flowmatching}, conditioned on the current visual-language prefix cache $\mathcal K_t$. The expert independently learns bimanual manipulation actions from demonstrations, without accessing observation-goal predictions or privileged teacher features. It generates 50-step action chunks containing joint and gripper commands for both arms. During inference, the first eight actions are executed before replanning with updated observations.

\subsection{Supervision and Three-Stage Optimization}
\label{sec:optimization}

We train the observation policy using goal and short-horizon action labels derived from demonstrations. Let $P_t$ and $P_t^*$ denote the current and demonstrated target observation poses, respectively. We define
$g_t^*=\Delta(P_t,P_t^*)$
and
$a_t^{\mathrm{look},*}=\Delta(P_t,P_{t+\delta})$,
where $\Delta(\cdot,\cdot)$ represents the relative 6D pose displacement and $\delta=2$ is the short-horizon supervision interval.

For pose regression, we use a scale-normalized Smooth L1 loss,
$\rho(x,y)=\operatorname{SmoothL1}(S^{-1}x,S^{-1}y)$.
The overall objective is
\begin{equation}
\begin{aligned}
\mathcal L={}&
\underbrace{
\rho(\hat a_t^{\mathrm{look}},
a_t^{\mathrm{look},*})
}_{\mathcal L_{\mathrm{look}}}
+
\underbrace{
\rho(\hat g_t^S,g_t^*)
}_{\mathcal L_{\mathrm{goal}}}\\
&+
\lambda_T
\underbrace{
\rho(\hat g_t^T,g_t^*)
}_{\mathcal L_{\mathrm{teacher}}}
+
\lambda_{\mathrm{KD}}
\underbrace{
\rho(\hat g_t^S,\operatorname{sg}(\hat g_t^T))
}_{\mathcal L_{\mathrm{KD}}}
+
\mathcal L_{\mathrm{task}},
\end{aligned}
\label{eq:total_objective}
\end{equation}
where $\mathcal L_{\mathrm{task}}$ is the masked conditional flow-matching loss for the manipulation expert.

Both observation-goal heads receive direct demonstration supervision, while the student additionally matches the detached teacher prediction through goal-level
distillation~\cite{hinton2015distillation}. The manipulation expert is optimized using task-action demonstrations without privileged action distillation.

We adopt three training stages: supervised initialization without distillation, progressive observation-goal distillation with a trainable teacher, and student refinement with a frozen teacher. The pretrained visual-language backbone remains frozen throughout training. Detailed optimization schedules and hyperparameters are provided in the supplementary material.
\begin{figure}
    \centering
    \includegraphics[width=1\linewidth]{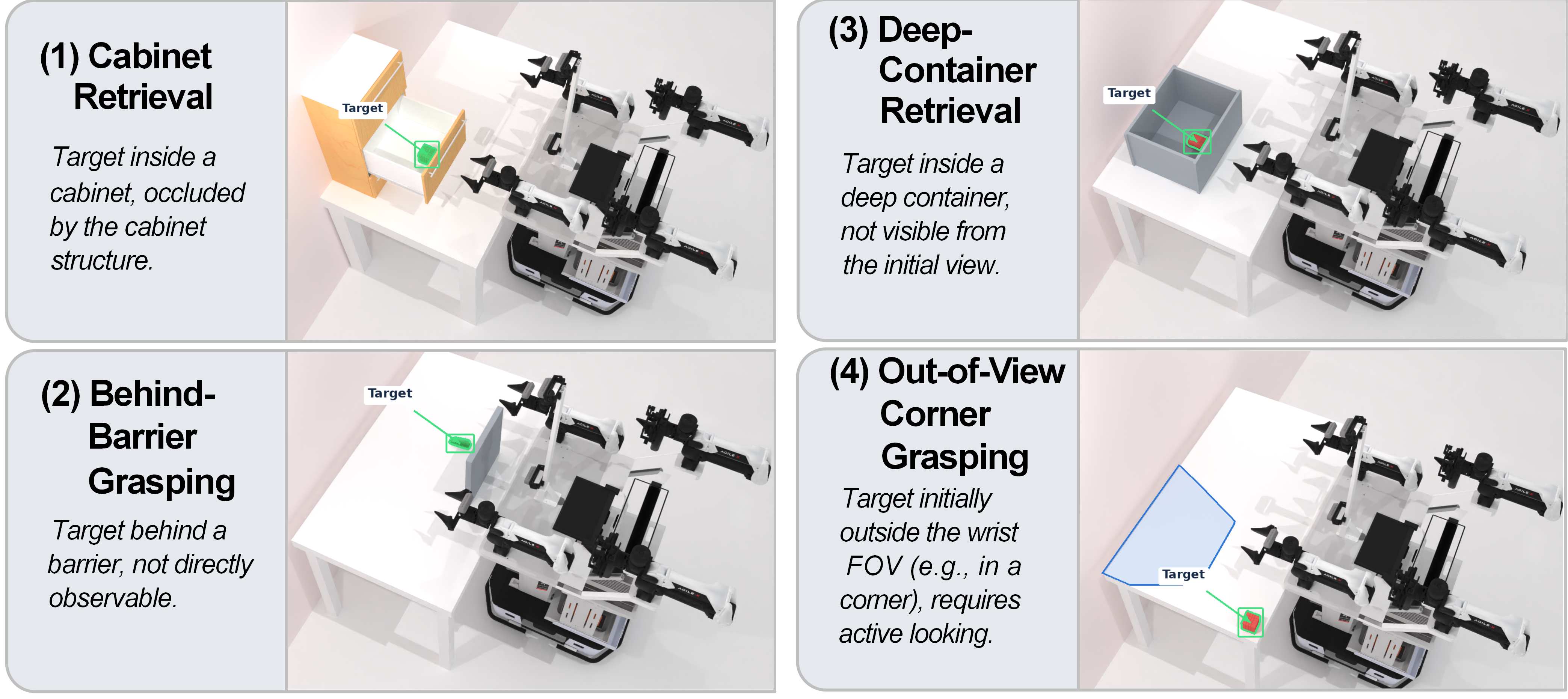}
    \caption{Four partially observable bimanual manipulation scenarios in our RoboTwin benchmark: (1) Cabinet Retrieval,
(2) Behind-Barrier Grasping,
(3) Deep-Container Retrieval, and
(4) Out-of-View Corner Grasping.}
    \label{fig:benchmark}
\end{figure}
\begin{figure}
    \centering
    \includegraphics[width=1\linewidth]{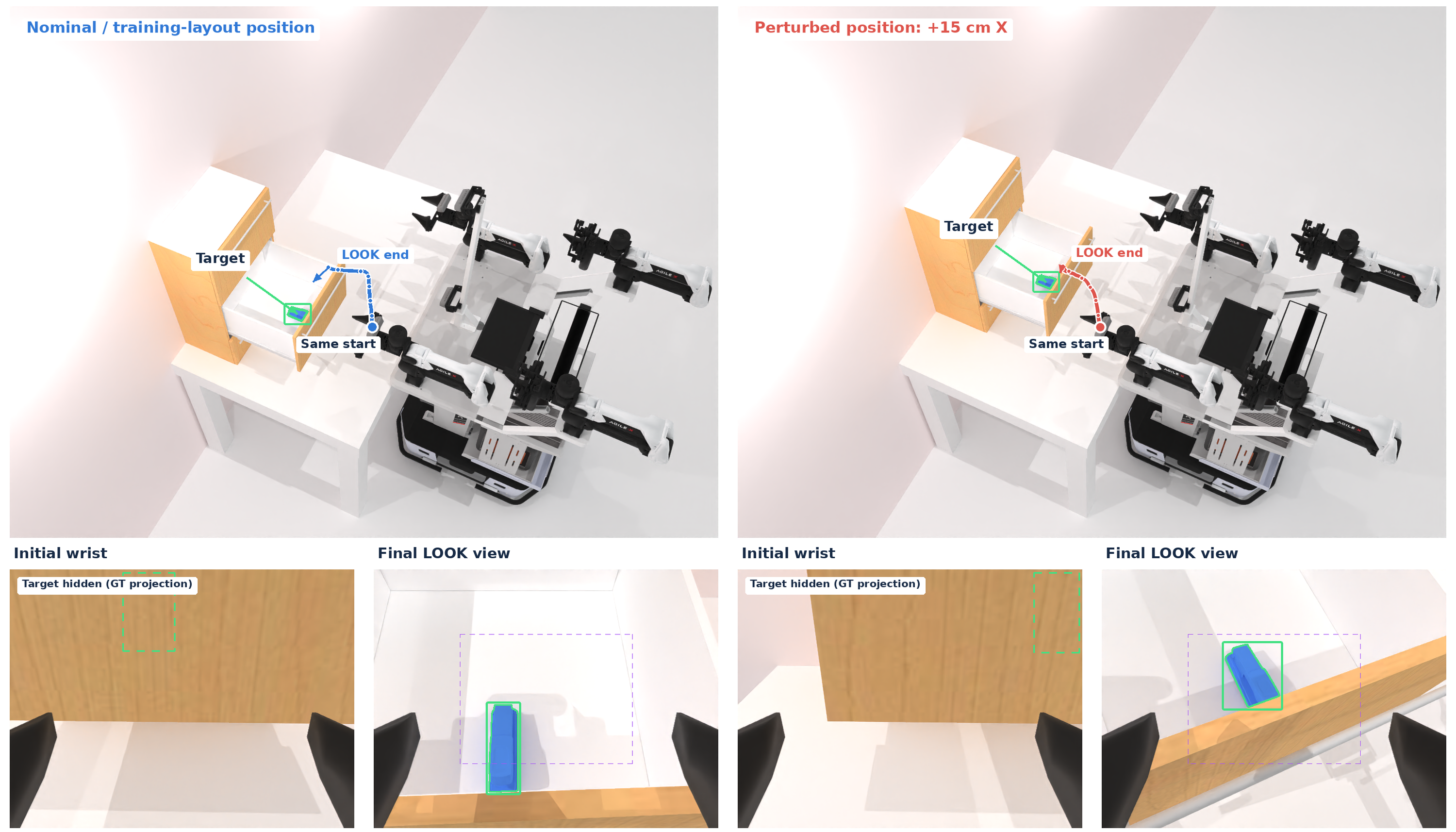}
    \caption{Qualitative visualization of spatial generalization.
We compare the original training configuration with an unseen spatially perturbed configuration, showing wrist-camera observation trajectories and corresponding visual observations.
Green solid and dashed boxes indicate the target object, while purple dashed boxes denote the designated observation region used to assess whether the target enters a suitable area within the wrist-camera image.}
    \label{fig:spatial_ood}
\end{figure}
\begin{table*}[h]
\centering
\caption{
Main results across four RoboTwin scenarios.
SR/SS (\%) and OT (s) are reported.
N/A indicates unavailable OT.
}
\label{tab:main_results}
\scriptsize
\setlength{\tabcolsep}{3pt}
\renewcommand{\arraystretch}{1.12}
\resizebox{\textwidth}{!}{
\begin{tabular}{l*{15}{c}}
\toprule
& \multicolumn{3}{c}{Cabinet}
& \multicolumn{3}{c}{Barrier}
& \multicolumn{3}{c}{Deep Container}
& \multicolumn{3}{c}{Out-of-View}
& \multicolumn{3}{c}{Average} \\
\cmidrule(lr){2-4}
\cmidrule(lr){5-7}
\cmidrule(lr){8-10}
\cmidrule(lr){11-13}
\cmidrule(lr){14-16}
Method
& SR$\uparrow$ & SS$\uparrow$ & OT$\downarrow$
& SR$\uparrow$ & SS$\uparrow$ & OT$\downarrow$
& SR$\uparrow$ & SS$\uparrow$ & OT$\downarrow$
& SR$\uparrow$ & SS$\uparrow$ & OT$\downarrow$
& SR$\uparrow$ & SS$\uparrow$ & OT$\downarrow$ \\
\midrule
TAVIS-Hands
& 15\% & 99.33\% & 23.62
& 0\% & 56.67\% & N/A
& 0\% & 77.33\% & N/A
& 0\% & 53.00\% & N/A
& 3.75\% & 71.58\% & N/A \\

$\pi_{0.5}$
& 54\% & \textbf{100.00\%} & 18.78
& 16\% & 95.67\% & 52.23
& 20\% & \textbf{100.00\%} & 13.67
& 8\% & 57.33\% & 119.27
& 24.50\% & 88.25\% & 50.99 \\

\textbf{Ours}
& \textbf{86\%} & \textbf{100.00\%} & \textbf{2.37}
& \textbf{21\%} & \textbf{99.33\%} & \textbf{1.73}
& \textbf{44\%} & \textbf{100.00\%} & \textbf{2.05}
& \textbf{18\%} & \textbf{100.00\%} & \textbf{2.50}
& \textbf{42.25\%} & \textbf{99.83\%} & \textbf{2.16} \\
\bottomrule
\end{tabular}
}
\end{table*}

\begin{table*}[h]
\centering
\caption{
Spatial generalization under unseen object and container locations without additional fine-tuning.
SR/SS (\%) and OT (s) are reported.
}
\label{tab:spatial_ood}
\scriptsize
\setlength{\tabcolsep}{3pt}
\renewcommand{\arraystretch}{1.12}
\resizebox{\textwidth}{!}{
\begin{tabular}{l*{15}{c}}
\toprule
& \multicolumn{3}{c}{Cabinet}
& \multicolumn{3}{c}{Barrier}
& \multicolumn{3}{c}{Deep Container}
& \multicolumn{3}{c}{Out-of-View}
& \multicolumn{3}{c}{Average} \\
\cmidrule(lr){2-4}
\cmidrule(lr){5-7}
\cmidrule(lr){8-10}
\cmidrule(lr){11-13}
\cmidrule(lr){14-16}
Method
& SR$\uparrow$ & SS$\uparrow$ & OT$\downarrow$
& SR$\uparrow$ & SS$\uparrow$ & OT$\downarrow$
& SR$\uparrow$ & SS$\uparrow$ & OT$\downarrow$
& SR$\uparrow$ & SS$\uparrow$ & OT$\downarrow$
& SR$\uparrow$ & SS$\uparrow$ & OT$\downarrow$ \\
\midrule
$\pi_{0.5}$
& 5\% & \textbf{65.00\%} & 170.12
& 12\% & 86.67\% & 56.25
& 3\% & 81.33\% & 208.51
& 5\% & 56.67\% & 100.57
& 6.25\% & 72.42\% & 133.86 \\

\textbf{Ours}
& \textbf{20\%} & \textbf{65.00\%} & \textbf{2.27}
& \textbf{15\%} & \textbf{97.33\%} & \textbf{1.73}
& \textbf{20\%} & \textbf{86.67\%} & \textbf{2.05}
& \textbf{9\%} & \textbf{98.67\%} & \textbf{2.50}
& \textbf{16.00\%} & \textbf{86.92\%} & \textbf{2.14} \\
\bottomrule
\end{tabular}
}
\end{table*}
\subsection{Wrist-Only Closed-Loop Inference}
\label{sec:closed_loop}

During deployment, the privileged teacher is discarded, and the policy operates exclusively on wrist RGB observations, proprioceptive states, and task instructions.

Execution begins in the LOOK phase. At each observation cycle, the student predicts an observation-goal residual
$\hat g_t^S=[\Delta\hat x_t,\Delta\hat\omega_t]$
and executes a short-horizon viewpoint adjustment. 
The controller evaluates predicted observation-goal arrival using
\begin{equation}
\chi_t=
\mathbb I\left[
\|\Delta\hat x_t\|_2\leq\varepsilon_x
\;\land\;
\|\Delta\hat\omega_t\|_2\leq\varepsilon_\omega
\right],
\label{eq:phase_transition}
\end{equation}
where $\varepsilon_x=0.035\,\mathrm{m}$ and
$\varepsilon_\omega=0.15\,\mathrm{rad}$.

To avoid premature switching caused by transient prediction errors, the transition is triggered only when $\chi_t=1$ for two consecutive observation cycles. The controller then switches once from LOOK to TASK, activating the $\pi_{0.5}$ manipulation expert.

During TASK, the expert repeatedly generates and executes action chunks using updated wrist observations, without returning to the LOOK phase. Task termination is determined by external success criteria or execution limits rather than a learned completion predictor.

This unidirectional closed-loop execution enables the robot to first acquire task-relevant visual information through active wrist-camera movement and then perform manipulation using the resulting observations, without requiring additional active cameras or privileged sensing at deployment.

%% file: sec/4_experiment.tex
\section{Experiments}
\label{sec:experiments}

\subsection{Benchmark Design and Evaluation Protocol}
\label{sec:benchmark}

\noindent\textbf{Benchmark.}
As illustrated in Fig.~\ref{fig:benchmark}, we establish four partially observable bimanual manipulation scenarios in RoboTwin 2.0~\cite{chen2025robotwin2}: \emph{Cabinet Retrieval}, \emph{Behind-Barrier Grasping}, \emph{Deep-Container Retrieval}, and \emph{Out-of-View Corner Grasping}. These tasks require active wrist-camera adjustment to acquire visual information obscured by structural occlusion, restricted viewpoints, or limited fields of view, without additional active cameras at deployment. We collect 350 demonstrations per scenario using RoboTwin scripted rollouts and rollouts controlled
by GPT-6.1 Sol~\cite{openai2026gpt61sol}, yielding 1,400 demonstrations in total.

\begin{table*}[t]
\centering
\caption{
Analysis of design choices across four RoboTwin
scenarios. SR/SS (\%) and OT (s) are reported.
}
\label{tab:ablations}
\scriptsize
\setlength{\tabcolsep}{3pt}
\renewcommand{\arraystretch}{1.12}
\resizebox{\textwidth}{!}{
\begin{tabular}{l*{15}{c}}
\toprule
& \multicolumn{3}{c}{Cabinet}
& \multicolumn{3}{c}{Barrier}
& \multicolumn{3}{c}{Deep Container}
& \multicolumn{3}{c}{Out-of-View}
& \multicolumn{3}{c}{Average} \\
\cmidrule(lr){2-4}
\cmidrule(lr){5-7}
\cmidrule(lr){8-10}
\cmidrule(lr){11-13}
\cmidrule(lr){14-16}
Method
& SR$\uparrow$ & SS$\uparrow$ & OT$\downarrow$
& SR$\uparrow$ & SS$\uparrow$ & OT$\downarrow$
& SR$\uparrow$ & SS$\uparrow$ & OT$\downarrow$
& SR$\uparrow$ & SS$\uparrow$ & OT$\downarrow$
& SR$\uparrow$ & SS$\uparrow$ & OT$\downarrow$ \\
\midrule
No History
& 79\% & 98.00\% & 2.00
& 11\% & 81.67\% & 1.33
& 22\% & 96.00\% & 1.43
& 4\% & 80.67\% & 7.64
& 29.00\% & 89.09\% & 3.10 \\
No Priv. Teacher
&61\%  &98.33\%  & 1.99
&19\% &97.00\%  & 1.85
&38\% &99.00\%  & 2.10
&14\%  &96.33\%  & 2.80
&33.00\% &97.67\%  & 2.19 \\

No Distill
& 60\% & 98.00\% & \textbf{1.92}
& 18\% & 90.99\% & \textbf{1.07}
& 36\% & 98.66\% & 1.43
& 13\% & 94.33\% & \textbf{1.77}
& 31.75\% & 95.50\% & \textbf{1.55} \\

No Goal
& 26\% & 37.67\% & 3.01
& 17\% & 84.67\% & 1.22
& 20\% & 84.67\% & \textbf{1.36}
& 7\% & 90.33\% & 2.14
& 17.50\% & 74.34\% & 1.93 \\

\midrule
\textbf{Ours}
& \textbf{86\%} & \textbf{100.00\%} & 2.37
& \textbf{21\%} & \textbf{99.33\%} & 1.73
& \textbf{44\%} & \textbf{100.00\%} & 2.05
& \textbf{18\%} & \textbf{100.00\%} & 2.50
& \textbf{42.25\%} & \textbf{99.83\%} & 2.16 \\
\bottomrule
\end{tabular}
}
\end{table*}
\noindent\textbf{Metrics.}
We evaluate both observation and manipulation using three metrics.
\emph{Task Success Rate (SR)} measures the percentage of episodes satisfying task-specific manipulation success conditions.
\emph{Search Score (SS)} quantifies observation quality using four levels: target not discovered ($0$), target visible ($1/3$), target entering the designated central observation region ($2/3$), and stable observation ($1$). Stable observation requires at least 80\% of target pixels to remain within the central region for three consecutive observation cycles. We compute
$\mathrm{SS}=\frac{100}{N}\sum_{i=1}^{N}s_i$.
\emph{Observation Time (OT)} measures the elapsed time until stable observation on episodes achieving task success and is averaged only over episodes satisfying this criterion. OT is reported as N/A when no valid observation time is available. Higher SR and SS are better, whereas lower OT indicates faster stable observation among qualifying episodes. As OT is conditioned on successful stable observation, it is interpreted jointly with observation quality and task success.

\subsection{Main Results}
\label{sec:main_results}

We compare POGD with fine-tuned $\pi_{0.5}$\cite{black2025pi05} and fine-tuned TAVIS-Hands $\pi_0$ checkpoint
\cite{spigler2026tavis} across four RoboTwin scenarios. Table~\ref{tab:main_results} reports scenario-wise SR and SS, together with the average performance.

POGD achieves the highest task success rate in all four scenarios, with an average SR of 42.25\%, compared with 24.50\% for $\pi_{0.5}$ and 3.75\% for TAVIS-Hands. The largest improvements over $\pi_{0.5}$ occur in Cabinet Retrieval (54\% to 86\%) and Deep-Container Retrieval (20\% to 44\%). POGD also improves average SS from 88.25 to 99.83 and reduces conditional OT from 50.99 to 2.16 seconds. Although POGD achieves high observation scores, task success remains limited in some scenarios.
We further analyze whether failures arise during active observation or subsequent manipulation. A detailed breakdown of observation-stage and manipulation-stage failures is provided in the supplementary material.

\subsection{Question-Driven Analysis}
\label{sec:analysis}

We investigate six questions:
\emph{(Q1)} Does the policy generalize beyond familiar spatial layouts?
\emph{(Q2)} Does temporal history improve observation?
\emph{(Q3)} Does privileged teacher information matter?
\emph{(Q4)} Does privileged goal distillation help?
\emph{(Q5)} Is explicit observation-goal modeling beneficial?
\emph{(Q6)} Does the approach benefit real-world manipulation?

\begin{figure*}[h]
    \centering
    \includegraphics[width=0.9\linewidth]{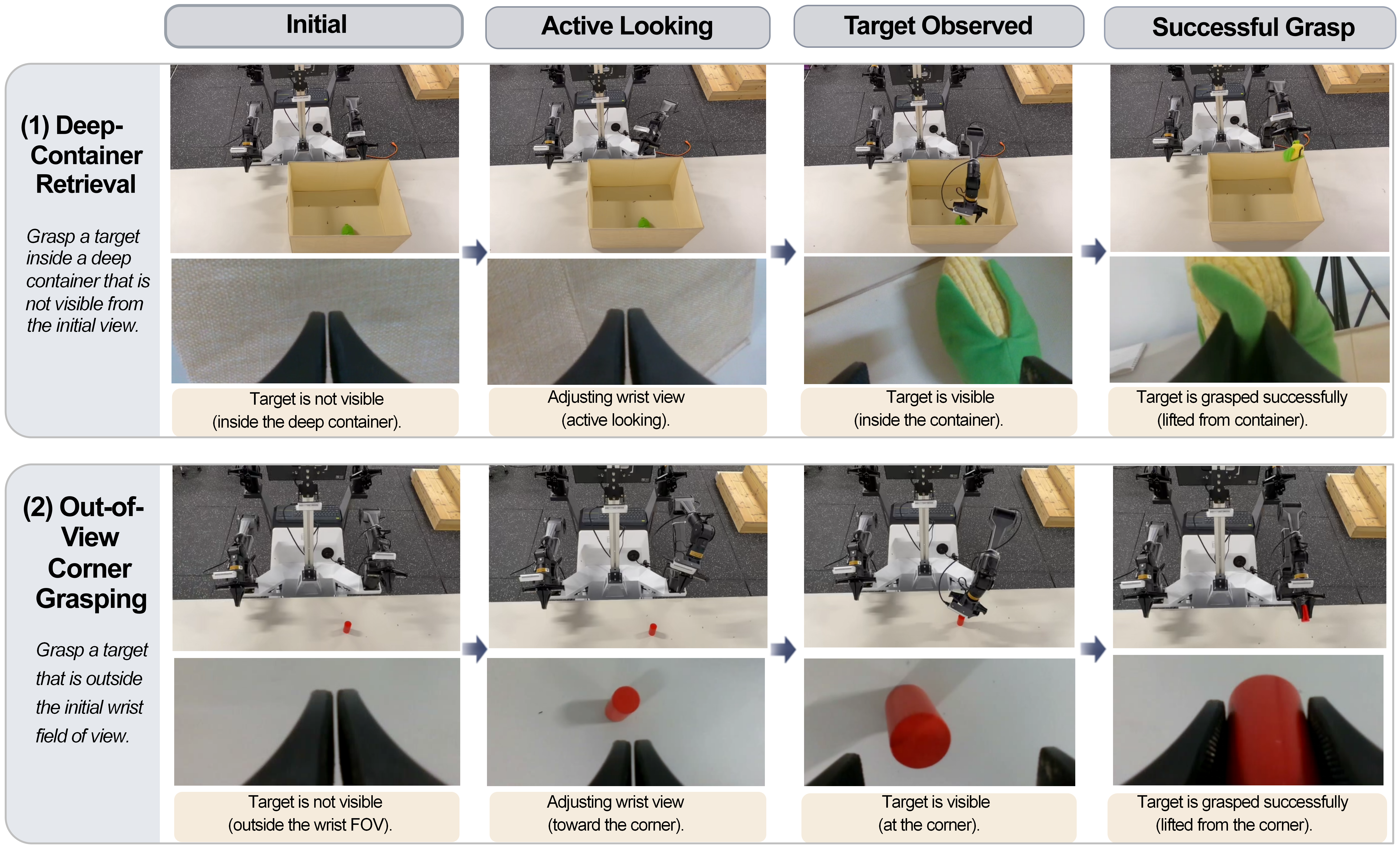}
    \caption{Qualitative real-world results of POGD in Deep-Container Retrieval (top) and Out-of-View Corner Grasping (bottom).
Each sequence illustrates four stages: initial observation, active viewpoint adjustment, successful target observation, and grasp execution.}
    \label{fig:realbot}
\end{figure*}
\noindent\textbf{Q1: Spatial generalization.}
To evaluate robustness beyond the training layouts, we test the observation policy under unseen spatial configurations without additional fine-tuning. Specifically, we translate the cabinet and target by 15 cm, the barrier and target by 4 cm, the deep container and target by 7.2 cm, and the out-of-view target by 3 cm. Local object--container relationships are preserved where applicable.

As shown in Table~\ref{tab:spatial_ood}, POGD outperforms $\pi_{0.5}$ , achieving higher average SR (16.00\% vs.\ 6.25\%) and SS (86.92 vs.\ 72.42), with substantially shorter conditional OT (2.14 vs.\ 133.86 seconds). POGD achieves higher task success in all four scenarios, while matching the Cabinet Search Score and improving Search Score in the other three. However, the performance decline relative to in-distribution results indicates that spatial shifts remain challenging. These findings suggest that the learned observation policy retains useful capabilities beyond familiar layouts.
Fig.~\ref{fig:spatial_ood} visualizes observation trajectories and wrist-camera views under the original and spatially perturbed configurations.

\noindent\textbf{Q2--Q5: Analysis of Design Choices.}
We conduct four controlled analyses to investigate how temporal history, privileged teacher inputs, privileged distillation, and explicit observation-goal modeling contribute to the proposed framework. Results are summarized in Table~\ref{tab:ablations}.

\noindent\textbf{Q2: Does temporal history help?}
During active viewpoint adjustment, the target may temporarily disappear from the wrist-camera field of view. Relying solely on the current observation may therefore discard previously acquired visual information, leading to redundant or ineffective search motions. To address this, POGD integrates historical visual features with proprioceptive states and executed motion feedback, enabling observation decisions to account for recent visual evidence and viewpoint changes. We evaluate this design by removing temporal history modeling (No History). Average SR decreases from 42.25\% to 29.00\%, while SS drops from 99.83\% to 89.09\%. The largest success-rate reductions occur in Deep-Container and Out-of-View tasks, suggesting that temporal context is particularly valuable when target visibility is intermittent.

\noindent\textbf{Q3: Does privileged teacher information matter?}
To distinguish the contribution of privileged
information from additional teacher supervision,
we introduce a non-privileged teacher control
that retains the original teacher encoders, 18-token representation, cross-attention module,
and goal prediction head, but replaces all
privileged inputs with fixed constants.
The teacher therefore receives no informative
head-camera RGB-D or ground-truth geometric
inputs, while retaining access to the student's
detached wrist features and history representation.
We use the same goal supervision, distillation
objectives, and training schedule as POGD.
As shown in Table~\ref{tab:ablations},
the non-privileged teacher control achieves
33.00\% average SR and 97.67\% SS, compared
with 42.25\% and 99.83\% for POGD, respectively.
The improvement under the same teacher-student
architecture supports the contribution of
informative privileged inputs beyond additional
teacher supervision alone.

\noindent\textbf{Q4: Does privileged distillation help?}

Our privileged teacher uses head-camera RGB-D observations
and geometric information to provide spatially informed
observation-goal supervision. Goal-level distillation helps
the student learn observation behaviors from the visual,
temporal, and proprioceptive cues available at deployment.
To evaluate this mechanism, No Distill removes the
teacher-to-student observation-goal distillation loss while
retaining demonstration-based goal supervision. Average SR
decreases from 42.25\% to 31.75\%, and SS drops from
99.83\% to 95.50\%. These results demonstrate the benefit of
teacher-guided goal distillation beyond direct
demonstration supervision, while Q3 further
isolates the contribution of privileged inputs.

\noindent\textbf{Q5: Is explicit observation-goal modeling beneficial?}
Rather than directly predicting observation movements, POGD introduces an explicit 6D observation-goal representation to separate the desired viewpoint from the short-horizon actions used to reach it. To investigate its contribution, No Goal removes goal prediction, goal-conditioned observation actions, and their associated supervision losses. Since goal-residual-based switching becomes unavailable, we use a fixed LOOK horizon determined by the median observation length of the training demonstrations in each scenario. Average SR decreases from 42.25\% to 17.50\%, while SS drops from 99.83\% to 74.34\%. These results support the effectiveness of the explicit goal-based observation framework.

\noindent\textbf{Q6: Does the approach benefit real-world manipulation?}
We evaluate Deep-Container Retrieval and Out-of-View Corner Grasping on physical robots. Each scenario contains 100 collected demonstrations, and each policy is evaluated over 40 trials.

\begin{table}[t]
\centering
\caption{
Real-world results over 40 trials per scenario.
SR (\%) and OT (s) are reported.
}
\label{tab:real_world}
\small
\renewcommand{\arraystretch}{1.1}
\begin{tabular*}{\columnwidth}
{@{\extracolsep{\fill}}lcccc@{}}
\toprule
& \multicolumn{2}{c}{Deep Container}
& \multicolumn{2}{c}{Out-of-View} \\
\cmidrule(lr){2-3}
\cmidrule(lr){4-5}
Method & SR$\uparrow$ & OT$\downarrow$
& SR$\uparrow$ & OT$\downarrow$ \\
\midrule
$\pi_{0.5}$ & 25.0\% & 51.24 & 27.5\% & 12.63 \\
\textbf{Ours} & \textbf{55.0\%} & \textbf{32.73}
& \textbf{50.0\%} & \textbf{11.96} \\
\bottomrule
\end{tabular*}
\end{table}

POGD improves SR from 25.0\% to 55.0\% in Deep-Container Retrieval and from 27.5\% to 50.0\% in Out-of-View Corner Grasping. It also reduces observation time in both scenarios. These results provide evidence that learned wrist-only active observation can benefit physical manipulation under limited visibility. Fig.~\ref{fig:realbot} shows representative real-world execution sequences, demonstrating how POGD actively adjusts wrist-camera viewpoints to reveal initially unseen targets before grasping.
For real-world adaptation, we fine-tune the simulation-pretrained POGD student using real-world demonstrations, while the $\pi_{0.5}$ baseline is fine-tuned from the pretrained $\pi_{0.5}$ base model.

%% file: sec/5_conclusion.tex
\section{Conclusion}
\label{sec:conclusion}
In this work, we introduce Privileged Observation-Goal Distillation (POGD), a framework designed to equip a pretrained VLA policy with active observation capabilities under partial observability. We construct four challenging RoboTwin scenarios to support active observation learning. Through comparisons with existing VLA policies, spatial generalization studies, and real-world evaluations, we investigate the effectiveness and robustness of learned observation behaviors. Our work highlights the potential of privileged observation-goal distillation to extend general-purpose VLA policies beyond passive perception, enabling active information acquisition for manipulation under partial observability.

%% file: sec/X_suppl.tex

\clearpage
\setcounter{page}{1}
\maketitlesupplementary

\section{Comprehensive Methodology and Architecture}
\label{app:method}

\subsection{Problem Formulation and Framework Overview}
\label{app:overview}

We study bimanual manipulation under partial observability, where scene occlusion and limited wrist-camera fields of view can hide task-relevant information. Policy execution is divided into active observation (LOOK) and task manipulation (TASK): the robot first adjusts a wrist-mounted viewpoint and then manipulates the target using updated observations.
At time $t$, the deployment observation is
\begin{equation}
 o_t=(I_t^L,I_t^R,p_t,\ell),
 \label{app:eq:observation}
\end{equation}
where $I_t^L$ and $I_t^R$ are the two wrist RGB images, $p_t\in\mathbb R^{28}$ includes six joint positions, one gripper state, and a seven-dimensional end-effector pose for each arm, and $\ell$ denotes the task instruction. The vision-language backbone receives a separate 14D joint-and-gripper state, while the observation branch encodes the full 28D proprioceptive state.

During training, the privileged teacher additionally receives
\begin{equation}
 z_t=(I_t^H,D_t^H,K_t,T_t^{WH},\xi_t^O,\xi_t^C),
 \label{app:eq:privileged_input}
\end{equation}
consisting of head-camera RGB-D observations, camera intrinsics, head-to-world extrinsics, and the 7D poses of the inspected object and selected wrist camera. Privileged observations are used only by the observation teacher during training, never as student or manipulation-expert inputs at deployment.

POGD comprises a frozen pretrained $\pi_{0.5}$ visual-language backbone, a student observation policy, a privileged observation teacher, and a separately trained manipulation expert. The teacher predicts a spatial observation-goal residual; the student learns the same goal from deployable wrist observations and generates short-horizon, goal-conditioned observation actions. A deterministic goal-arrival rule triggers a single LOOK-to-TASK transition. There is no learned task-completion head or transition back to LOOK.

\subsection{Shared Visual-Language Encoding and Temporal Features}
\label{app:encoding}

We freeze the pretrained SigLIP--PaliGemma backbone of $\pi_{0.5}$ throughout training. The visual inputs are dual-wrist RGB images, and the backbone also processes the task instruction and a serialized 14D state containing six joint positions and one gripper state per arm. Each original $640\times480$ wrist image is resized with its aspect ratio preserved to $224\times168$ and vertically padded by 28 pixels on each side to $224\times224$.

For each observation-history window, the backbone yields historical pooled prefix features $f_\tau$, current wrist-image tokens $V_t$, and a current prefix key-value cache $\mathcal K_t$ for the manipulation expert. Each wrist-image token map is adaptively average-pooled to a $4\times4$ grid, yielding 32 current tokens across both cameras, which are projected to 128 dimensions.

We use a four-element history ($H=4$). Let $m_\tau\in\mathbb R^7$ contain the executed 6D motion of the selected observation arm between recorded states and its gripper state, and let $b\in\{L,R\}$ identify that arm. Its identity is specified by task-instruction keywords rather than learned by an arm-selection policy. Historical embeddings are
\begin{equation}
 e_\tau=A_{\mathrm{look}}(f_\tau)
       +E_p([p_\tau,m_\tau])+E_b(b),
 \label{app:eq:history_embedding}
\end{equation}
where $A_{\mathrm{look}}$ is a trainable Look Adapter, $E_p$ is a proprioception--motion MLP, and $E_b$ is an arm embedding. The observation feature is
\begin{equation}
 h_t=\operatorname{GRU}(e_{t-H+1:t})_{\mathrm{last}}
     +\operatorname{Mean}(W_VV_t)\in\mathbb R^{128}.
 \label{app:eq:history_feature}
\end{equation}
The temporal motion inputs describe the actual measured execution rather than only commanded actions.

In simulation, the physics time step is $0.004$\,s and states are recorded every eight physics steps ($0.032$\,s). Adjacent historical elements are separated by two recorded frames ($0.064$\,s), so the four-element history spans $0.192$\,s from first to last element. Real-world histories instead use four consecutive samples at 20\,Hz and span $0.15$\,s.

\subsection{Privileged RGB-D Spatial Encoding and Teacher}
\label{app:teacher}

\noindent\textbf{Head RGB-D encoding.}
The training-only head-camera RGB image is encoded by three convolutional blocks: $3\!\rightarrow\!32$ channels with a $5\times5$ kernel and stride 2, GroupNorm and GELU; $32\!\rightarrow\!64$ channels with a $3\times3$ kernel and stride 2, GroupNorm and GELU; and $64\!\rightarrow\!128$ channels with a $3\times3$ kernel and stride 2, followed by GELU. Adaptive average pooling yields 16 RGB tokens on a $4\times4$ grid.

Head RGB and aligned depth are resized to $224\times224$; depth uses nearest-neighbor interpolation, and the intrinsics are adjusted consistently with the image transformation. For a head-camera pixel $u=(u_x,u_y)$ with finite positive depth, the world-coordinate back-projection is
\begin{equation}
 X_t^W(u)=R_t^{WH}\!\left[D_t^H(u)K_t^{-1}
 \begin{pmatrix}u_x\\u_y\\1\end{pmatrix}\right]+t_t^{WH},
 \label{app:eq:backprojection}
\end{equation}
where $R_t^{WH}$ and $t_t^{WH}$ are the head-to-world rotation and translation. Only finite depth values satisfying $D_t^H(u)>0$ contribute to grid-cell means. A cell with no valid depth is masked in the teacher's attention module.

Each RGB-D token combines appearance, 2D position, and an aggregated 3D world coordinate:
\begin{equation}
 z_{t,j}^{\mathrm{rgbd}}=E_{\mathrm{rgb}}(I_t^H)_j
 +\phi_{2D}(u_j)+\phi_{3D}(\bar X_{t,j}^W).
 \label{app:eq:rgbd_token}
\end{equation}
Both positional encodings concatenate the raw coordinates with sine/cosine encodings at frequencies $\pi,2\pi,4\pi,8\pi$, followed by a linear projection.

\noindent\textbf{Geometric tokens.}
The object and selected wrist-camera poses use a shared learned projection and type-specific embeddings:
\begin{equation}
 z_t^O=W_G\xi_t^O+e_O,\qquad
 z_t^C=W_G\xi_t^C+e_C.
 \label{app:eq:geometry_tokens}
\end{equation}
The geometric poses already contain their Cartesian positions; no additional 3D positional encoding is applied. The resulting 18 teacher tokens are
\begin{equation}
 Z_t=[z_t^O,z_t^C,z_{t,1}^{\mathrm{rgbd}},\ldots,
 z_{t,16}^{\mathrm{rgbd}}]\in\mathbb R^{18\times128}.
 \label{app:eq:teacher_tokens}
\end{equation}

\noindent\textbf{Teacher fusion and goal prediction.}
The teacher cross-attends from detached projected student wrist tokens to privileged tokens, with an attention width of 128 and four heads:
\begin{equation}
 \begin{aligned}
 Q_t&=\operatorname{sg}(W_VV_t),\\
 \bar h_t^T&=\operatorname{Mean}\!\left[
 \operatorname{LN}\bigl(Q_t+
 \operatorname{CrossAttn}(Q_t,Z_t,Z_t)\bigr)\right].
 \end{aligned}
 \label{app:eq:teacher_attention}
\end{equation}
Here $\operatorname{sg}$ denotes stop-gradient and $\operatorname{LN}$ is layer normalization. The teacher predicts
\begin{equation}
 \hat g_t^T=S\,G_T([\bar h_t^T,\operatorname{sg}(h_t)]),
 \quad S=\operatorname{diag}(s_pI_3,s_rI_3),
 \label{app:eq:teacher_goal}
\end{equation}
with $s_p=0.05$\,m and $s_r=0.25$\,rad. The first three goal dimensions are world-frame translations and the last three are axis-angle rotation vectors under a left-multiplicative rotation convention. A rigid wrist-camera mount maps the desired end-effector observation pose to the associated camera viewpoint. The teacher supervises observation goals, not manipulation actions.

\subsection{Student Goal Prediction and Closed-Loop Observation}
\label{app:student}

The student's goal head and short-horizon action head predict
\begin{equation}
 \begin{aligned}
 \tilde g_t^S&=G_S(h_t),&\quad \hat g_t^S&=S\tilde g_t^S,\\
 \hat a_t^{\mathrm{look}}&=S A_L([h_t,\tilde g_t^S]).
 \end{aligned}
 \label{app:eq:student_heads}
\end{equation}
Here $\hat g_t^S\in\mathbb R^6$ is the physical-scale goal residual and $\hat a_t^{\mathrm{look}}\in\mathbb R^6$ is the next end-effector observation increment. The observation arm is selected from the task instruction, and the nonselected arm and gripper states are maintained during LOOK. Each requested LOOK increment is bounded to a maximum translation norm of $0.05$\,m and a maximum axis-angle rotation norm of $0.25$\,rad. Both predictions are refreshed after every short observation action.

Let $\hat g_t^S=[\Delta\hat x_t,\Delta\hat\omega_t]$. Goal arrival is judged using the student's prediction alone:
\begin{equation}
 \chi_t=\mathbb I\bigl[
 \|\Delta\hat x_t\|_2\leq\varepsilon_x\ \land\
 \|\Delta\hat\omega_t\|_2\leq\varepsilon_\omega\bigr],
 \label{app:eq:arrival}
\end{equation}
where $\varepsilon_x=0.035$\,m and $\varepsilon_\omega=0.15$\,rad. To suppress transient arrivals, a counter is updated as
\begin{equation}
 n_t=\begin{cases}n_{t-1}+1,&\chi_t=1,\\0,&\chi_t=0,
 \end{cases}\quad n_{\mathrm{init}}=0.
 \label{app:eq:arrival_counter}
\end{equation}
The controller switches once from LOOK to TASK after two consecutive successful arrival checks ($n_t\geq2$). This gate does not use privileged perception, ground-truth target visibility, or a learned visibility/readiness classifier. LOOK timeouts stop execution and are counted as failures; they do not force TASK activation. During TASK the policy uses updated wrist observations for action replanning but never re-enters LOOK.

\subsection{Manipulation Action Expert}
\label{app:expert}

The $\pi_{0.5}$ manipulation expert takes the current visual-language prefix cache $\mathcal K_t$ and predicts bimanual action chunks. It is independent of privileged teacher features, student observation-goal estimates, and GRU history features. Each physical command has 14 dimensions, with six joints and one gripper command per arm. Demonstration joint targets are converted to offsets from the measured state at the beginning of each chunk:
\begin{equation}
 \begin{aligned}
 a_{t,k}^*=\bigl[&q_{t,k}^{L,*}-q_t^L,\ \gamma_{t,k}^{L,*},\\
                   &q_{t,k}^{R,*}-q_t^R,\ \gamma_{t,k}^{R,*}\bigr].
 \end{aligned}
 \label{app:eq:joint_action}
\end{equation}
Gripper targets remain in their commanded representation. The 14 effective values are normalized with per-dimension first/99th percentiles of the training data and then padded to 32 dimensions. Specifically,
\begin{equation}
 \tilde x=2\frac{x-q_{0.01}}{q_{0.99}-q_{0.01}+10^{-6}}-1.
 \label{app:eq:quantile_norm}
\end{equation}
This is percentile-based normalization, not mean--variance standardization; out-of-quantile values are not necessarily clipped into $[-1,1]$. The action normalization in Eq.~\eqref{app:eq:quantile_norm} is distinct from the fixed pose scaling $S$ in Eq.~\eqref{app:eq:teacher_goal}.

Let $A_t^*\in\mathbb R^{K\times32}$ be a normalized demonstration chunk. For Gaussian noise $\epsilon$ and $\tau\sim\mathcal U(0,1)$, conditional flow matching uses
\begin{equation}
 A_t^\tau=(1-\tau)A_t^*+\tau\epsilon,
 \qquad u_t^*=\epsilon-A_t^*.
 \label{app:eq:flow}
\end{equation}
At test time, action sampling integrates the learned velocity field backward from $\tau=1$ to $\tau=0$ using 10 steps. In simulation, $K=50$ and the first eight actions of each chunk are executed before replanning. Only the first 14 dimensions are retained and denormalized into executable commands. All joint offsets in a chunk are reconstructed relative to the same measured joint-state anchor at the time of chunk generation, rather than cumulatively added to previous predicted actions. The simulation TASK phase has an internal limit of 5,000 decisions, subject to the smaller episode-level budget. Termination follows task success, timeout, controller/safety failures, or other execution limits rather than a learned completion head.

\subsection{Observation Labels and Training Objectives}
\label{app:objectives}

\noindent\textbf{LOOK/TASK boundaries and goal labels.}
Simulation demonstration recorders explicitly store $\mathrm{phase}=0$ for LOOK and $\mathrm{phase}=1$ for TASK; the boundary is determined by the data-collection controller, not inferred afterward from the student's arrival prediction. For each planned LOOK segment $j$, the scene planner selects an absolute target end-effector observation pose $P_j^*$ from candidate viewpoints using visibility, occlusion, reachability, and collision checks. The candidate is validated after the observation motion. Only demonstrations passing the required stable-observation and task-success filtering are retained.

All recorded time steps belonging to the same observation plan share $P_j^*$; however, the target residual changes with the actual end-effector pose $P_t$. The target is the planner-selected observation pose, not necessarily the first frame satisfying stable visibility or a globally optimal viewpoint. If a collector produces multiple distinct observation plans, each plan has its own fixed target. In the real-world training data, the goal pose is instead the actual forward-kinematics end-effector pose at the manually annotated observation\_ready event.

\begin{figure*}[t]
    \centering
    \includegraphics[width=\textwidth]{
        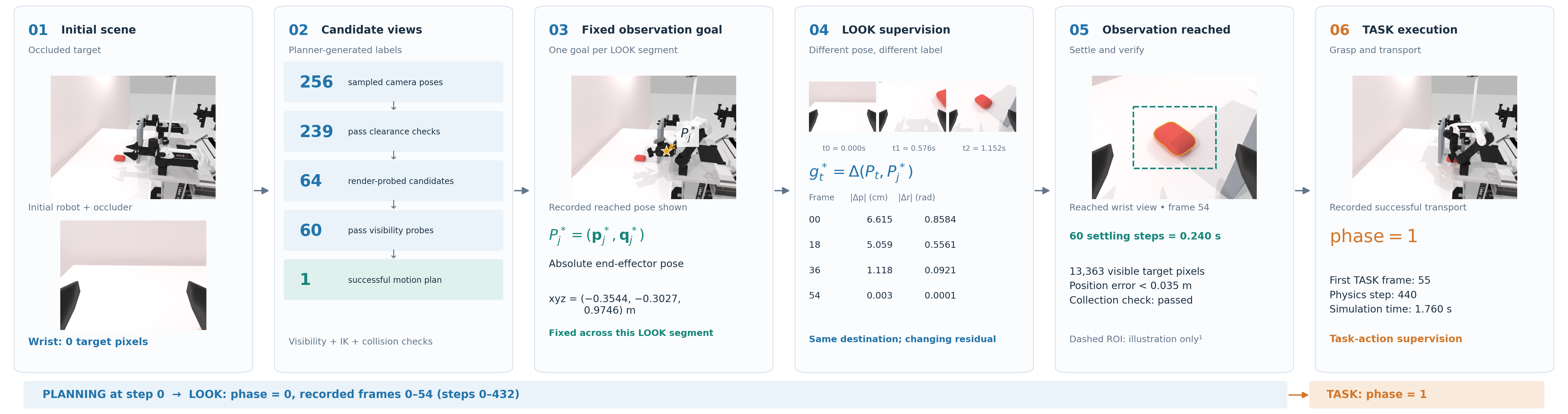
    }
    \caption{\textbf{Observation-goal construction
    and LOOK/TASK demonstration labeling.}
    Starting from a partially occluded scene,
    the planner samples candidate viewpoints
    and selects a feasible observation pose
    based on visibility, reachability, and
    collision constraints.
    The selected end-effector pose $P_j^*$
    remains fixed within a LOOK segment,
    while the supervision target
    $g_t^*=\Delta(P_t,P_j^*)$ is recomputed
    at each time step as the robot moves.
    After the observation goal is reached
    and target visibility is verified,
    the recorded demonstration transitions
    from LOOK ($\mathrm{phase}=0$) to TASK
    ($\mathrm{phase}=1$) for manipulation.}
    \label{fig:app_observation_goal}
\end{figure*}

As illustrated in Fig.~\ref{fig:app_observation_goal},
the selected observation goal remains fixed
within each LOOK segment, while its relative
pose residual changes with the robot's motion.
The recorded phase labels determine the
LOOK/TASK supervision boundary.

For end-effector pose $P=(x,R)$, define the relative 6D displacement
\begin{equation}
 \Delta(P_a,P_b)=\begin{bmatrix}
 x_b-x_a\\ \operatorname{Log}(R_bR_a^\top)^\vee
 \end{bmatrix}.
 \label{app:eq:pose_delta}
\end{equation}
The observation-goal and short-action targets are
\begin{equation}
 g_t^*=\Delta(P_t,P_j^*),\qquad
 a_t^{\mathrm{look},*}=\Delta(P_t,P_{t+\delta}).
 \label{app:eq:look_targets}
\end{equation}
In simulation $\delta=2$ recorded frames, corresponding to $0.064$\,s. For aligned 20\,Hz real-world training data, $\delta=1$ corresponds to $0.05$\,s. Both labels use the selected observation arm and its measured pose.

\noindent\textbf{Observation losses.}
With $S=\operatorname{diag}(s_pI_3,s_rI_3)$, define the scale-normalized regression loss
\begin{equation}
 \rho(x,y)=\operatorname{SmoothL1}(S^{-1}x,S^{-1}y).
 \label{app:eq:rho}
\end{equation}
The loss terms are
\begin{equation}
 \begin{aligned}
 \mathcal L_{\mathrm{look}}&=\rho(\hat a_t^{\mathrm{look}},a_t^{\mathrm{look},*}),\\
 \mathcal L_{\mathrm{goal}}&=\rho(\hat g_t^S,g_t^*),\\
 \mathcal L_{\mathrm{teacher}}&=\rho(\hat g_t^T,g_t^*),\\
 \mathcal L_{\mathrm{KD}}&=\rho(\hat g_t^S,\operatorname{sg}(\hat g_t^T)).
 \end{aligned}
 \label{app:eq:obs_losses}
\end{equation}
Both goal heads are directly supervised by recorded targets, and the student additionally matches detached privileged-teacher predictions. The knowledge-distillation gradient does not update the teacher. No privileged manipulation-action distillation is performed.

\noindent\textbf{Manipulation loss.}
The manipulation expert is trained on normalized, padded action chunks with a validity mask for future chunk steps. With $M_{t,k}=1$ for valid targets, its masked flow-matching objective is
\begin{equation}
 \mathcal L_{\mathrm{task}}=\mathbb E\!\left[
 \frac{\displaystyle\sum_{k=1}^{K}M_{t,k}
 \left\|F_\theta(A_t^\tau,\tau\mid\mathcal K_t)_k-u_{t,k}^*\right\|_2^2}
 {32\displaystyle\sum_{k=1}^{K}M_{t,k}}
 \right].
 \label{app:eq:task_loss}
\end{equation}
The denominator reflects the 32-dimensional padded model representation and masks invalid future \emph{time steps}; this definition does not imply a separate feature-dimension mask over the 14 effective control coordinates. The joint objective, evaluated only on samples with the relevant supervision, is
\begin{equation}
 \boxed{\mathcal L=\mathcal L_{\mathrm{look}}
 +\mathcal L_{\mathrm{goal}}
 +\lambda_T\mathcal L_{\mathrm{teacher}}
 +\lambda_{\mathrm{KD}}\mathcal L_{\mathrm{KD}}
 +\mathcal L_{\mathrm{task}}.}
 \label{app:eq:total_loss}
\end{equation}

\subsection{Optimization and Training Schedule}
\label{app:optimization}

We train the observation branch and manipulation action expert jointly; the pretrained SigLIP--PaliGemma backbone remains frozen. The action expert is fully fine-tuned. Training uses four GPUs, per-GPU batch size 64, global batch size 256, and gradient accumulation factor 1. Each GPU processes 16 LOOK windows and 48 TASK windows per update. LOOK samples are balanced by scenario, while TASK windows are uniformly shuffled. The optimizer(AdamW) settings are $(\beta_1,\beta_2)=(0.9,0.999)$, numerical stability constant $10^{-8}$, weight decay $0.01$, and gradient-norm clipping threshold 10.

\begin{table}[t]
\centering
\caption{Three-stage simulation optimization. The teacher is trainable in Stages I--II and frozen in Stage III.}
\label{app:tab:training_stages}
\small
\setlength{\tabcolsep}{3pt}
\renewcommand{\arraystretch}{1.12}
\begin{tabular*}{\columnwidth}{@{\extracolsep{\fill}}lcccc@{}}
\toprule
Stage & Steps & Look/teacher LR & Expert LR & $\lambda_{\mathrm{KD}}$ \\
\midrule
I: supervised & 1,500 & $3\times10^{-4}$ & $10^{-5}$ & 0 \\
II: distill & 2,500 & $10^{-4}$ & $5\times10^{-6}$ & $0\to0.25$ \\
III: refine & 1,250 & $3\times10^{-5}$ & $10^{-6}$ & 0.25 \\
\bottomrule
\end{tabular*}
\end{table}

Stage I jointly trains the student observation branch,
privileged teacher, and manipulation expert with
$\lambda_T=1.0$ and $\lambda_{\mathrm{KD}}=0$.
Stage II keeps the teacher trainable with
$\lambda_T=1.0$, while linearly increasing
$\lambda_{\mathrm{KD}}$ from 0 to 0.25.
In Stage III, the teacher is frozen and its
supervised loss is disabled ($\lambda_T=0$),
while the student continues to receive
distillation supervision from the frozen teacher
with $\lambda_{\mathrm{KD}}=0.25$.
The framework uses supervised imitation learning
and goal-level distillation without reinforcement
learning.

\section{Experimental Setup and Evaluation Protocol}
\label{app:experiments}

\subsection{Simulation Scenarios and Demonstration Collection}
\label{app:sim_dataset}

We construct four partially observable bimanual scenarios in RoboTwin 2.0: Cabinet Retrieval, Behind-Barrier Grasping, Deep-Container Retrieval, and Out-of-View Corner Grasping. Their initial configurations require wrist-camera movement to reveal objects affected by structural occlusion, restricted viewing angles, or limited fields of view.

The main simulation demonstration library contains 350 successful demonstrations per scenario, for a total of 1,400. For each scenario, 300 demonstrations originate from scripted collection and 50 from GPT-6.1 Sol-assisted interactive collection. In the latter, the LOOK phase remains a scripted, planned observation movement; the language model primarily supports subsequent operation decisions during TASK. We do not characterize these LOOK motions as GPT-generated active-viewpoint policies.

The collection controller first searches candidate observation poses using visibility, occlusion, reachability, and collision checks; it then executes the planned LOOK movement, verifies observation quality, and records a transition to TASK before grasping or transporting the target. The recorder stores explicit phase labels, selected-arm identity, observation-plan target poses, camera observations, and robot state/action streams. Demonstrations that fail the stable-observation requirement or the task-success filtering are discarded. Thus, the reported 350 demonstrations per scenario refer to retained collection records, not the number of attempted rollouts.

The training random seed is 42. The main evaluation uses a separate standardized set of 100 episodes per scenario, with environment seeds 10000--10099. The held-out goal-prediction evaluation described in Sec.~\ref{app:goal_accuracy} uses independently collected LOOK demonstrations outside the training library; it is not a random evaluation on the 1,400 training episodes.

\subsection{Simulation Control Frequencies, Budgets, and Spatial Shifts}
\label{app:sim_control}

The simulator advances at $0.004$\,s per physics step (250\,Hz), recording data every eight physics steps (31.25\,Hz). Each LOOK request covers 16 physics steps, with a nominal duration of $0.064$\,s (15.625\,Hz). The joint-target controller may retime trajectories for motion constraints; therefore, realized action durations can exceed these nominal durations. The internal LOOK budget is 500 decisions (about 32\,s of nominal motion), and the internal TASK budget is 5,000 decisions, usually truncated by a smaller outer episode budget. LOOK timeout does not force the controller to switch to TASK. Controller failure, prolonged stagnation, achieved physical success, or the episode budget can terminate execution early.

\begin{table}[t]
\centering
\caption{Simulation evaluation budgets and spatial perturbations. OOD translations preserve local object--container relationships where applicable.}
\label{app:tab:scenario_budgets}
\small
\setlength{\tabcolsep}{4pt}
\begin{tabular*}{\columnwidth}{@{\extracolsep{\fill}}lcc@{}}
\toprule
Scenario & Episode limit & OOD shift \\
\midrule
Cabinet Retrieval & 600 decisions & 15\,cm \\
Behind-Barrier & 1,000 decisions & 4\,cm \\
Deep-Container & 1,000 decisions & 7.2\,cm \\
Out-of-View & 500 decisions & 3\,cm \\
\bottomrule
\end{tabular*}
\end{table}

For spatial generalization, we evaluate without additional fine-tuning under unseen object/container locations, with the perturbation magnitudes summarized in Table~\ref{app:tab:scenario_budgets}. We apply the same evaluation protocol to the compared methods. These tests measure robustness to specified spatial displacements rather than unconstrained embodiment or scene generalization.

\subsection{Search Score, Observation Time, and Task Success}
\label{app:metrics}

\noindent\textbf{Task success criteria.}
We define task success using scenario-specific physical
conditions, all of which must be satisfied simultaneously.
An object is considered grasped only when both fingers
of the same gripper contact the target, with the sum of
contact-impulse magnitudes exceeding $10^{-5}$ for each
finger. For \emph{Cabinet Retrieval}, the grasped object
must lie entirely outside the horizontal projection of
the opened drawer; merely lifting it above the drawer
does not count as success. For \emph{Behind-Barrier
Grasping}, the grasped object must be lifted more than
$5\,\mathrm{cm}$ above its initial height and pass entirely
to the robot-facing side of the barrier, maintaining
a clearance greater than $5\,\mathrm{mm}$ from the barrier
surface. For \emph{Deep-Container Retrieval}, the grasped
object must be lifted more than $5\,\mathrm{cm}$ and its
horizontal projection must be completely separated from
that of the container's bounding box. For \emph{Out-of-View Corner Grasping},
success requires the object to remain grasped and be
lifted more than $5\,\mathrm{cm}$ above its initial height.

\noindent\textbf{Evaluation LOOK window.}
For each evaluation trajectory $i$, we define the
end of the LOOK evaluation window as the earliest
time at which the target has remained continuously
visible for at least $0.50\,\mathrm{s}$.
Let $M_{i,t}$ denote the visible instance-segmentation
mask of the designated target object in the selected
wrist-camera image at time $t$. Valid visibility is
defined as
\begin{equation}
v_{i,t}=\mathbb{I}\left[|M_{i,t}|\geq 30\right].
\label{app:eq:valid_visibility}
\end{equation}
The window terminates when $v_{i,t}=1$ has been
maintained continuously for $0.50\,\mathrm{s}$,
as measured using evaluation timestamps.
Any interruption resets the consecutive-visibility
duration. If this condition is never satisfied,
the window is censored at the applicable evaluation
endpoint. Furthermore, the window is truncated by the actual LOOK→TASK boundary.

Visibility is evaluated at the original
$640\times480$ image resolution using only the
actually rendered visible pixels of the designated
target. Other objects, amodal masks, and complete
object projections are excluded. The 30-pixel
threshold is identical to the target-detection
threshold used in Search Score.
Importantly, window termination does not require
the target to lie within the central ROI or remain
spatially stationary.This window is defined for offline evaluation
and does not control the policy's
LOOK-to-TASK transition.

Task Success Rate (SR) is the percentage of evaluation episodes satisfying the scenario-specific physical manipulation success criterion. Search Score (SS) is an \emph{observation-only} metric, separate from whether manipulation succeeds. Target detection requires at least 30 visible target pixels. The per-cycle observation score $s_{i,t}$ for episode $i$ has four levels:
\begin{equation}
 s_{i,t}=\begin{cases}
 0, & \text{target not detected},\\
 \tfrac13, & \text{detected but not qualified},\\
 \tfrac23, & \text{qualified but not stable},\\
 1, & \text{stable qualified observation}.
 \end{cases}
 \label{app:eq:search_levels}
\end{equation}
A qualified observation requires at least 30 visible target pixels and at least 80\% of all visible target pixels inside the central image region $[0.25,0.25,0.75,0.75]$ in normalized image coordinates. Stable observation requires this qualified condition for three consecutive observation cycles.

The episode-level score is the maximum
observation level attained within the
evaluation LOOK window:
\begin{equation}
S_i=\max_{t\in\mathcal W_i}s_{i,t},
\qquad
\mathrm{SS}=\frac{100}{N}\sum_{i=1}^{N}S_i.
\label{app:eq:search_score}
\end{equation}

Observation Time (OT) is measured from the start of LOOK to the first confirmed stable observation. If stability is not achieved, the observation time is treated as censored at the applicable protocol or episode endpoint; the reported mean OT is conditional on episodes achieving task success and stable observation, and is N/A if there are no qualifying episodes. Because OT is conditional, lower reported values should be interpreted jointly with SR and SS rather than as an unconditional measure of efficiency.

SS and Stable@Switch capture different events. SS records the best observation obtained within the evaluation LOOK window, whereas Stable@Switch checks whether the stability condition holds at the actual LOOK-to-TASK transition. Consequently, an episode may achieve $S_i=1$ earlier yet fail to satisfy Stable@Switch when TASK begins. The phase switch is driven exclusively by the predicted goal residual in Eq.~\eqref{app:eq:arrival}, not by this offline visibility evaluation or ground-truth target visibility.

\subsection{Baselines and Comparison Protocol}
\label{app:baselines}

POGD, the fine-tuned $\pi_{0.5}$ baseline, and the fine-tuned TAVIS-Hands $\pi_0$ checkpoint are trained on the same four-scenario 1,400-demonstration library, with 5,250 optimization steps, global batch size 256, and common simulation evaluation seeds 10000--10099 for each scenario. Their pretrained initializations, sensor interfaces, trainable parameters, and action chunk formats follow their respective implementations and are therefore not identical.

\begin{table*}[t]
\centering
\caption{Simulation training and interface differences between POGD and fine-tuned baselines. ``Commanded state'' denotes the state interface used by the corresponding baseline implementation.}
\label{app:tab:baseline_protocol}
\small
\setlength{\tabcolsep}{5pt}
\renewcommand{\arraystretch}{1.15}
\begin{tabular*}{\textwidth}{@{\extracolsep{\fill}}lp{0.27\textwidth}p{0.25\textwidth}p{0.23\textwidth}@{}}
\toprule
Setting & POGD & $\pi_{0.5}$ baseline & TAVIS-Hands $\pi_0$ \\
\midrule
Initialization & Official $\pi_{0.5}$ Base (converted) & Official $\pi_{0.5}$ Base (converted) & Released GR1T2 checkpoint \\
RGB inputs & Dual wrist & Head + dual wrist & Dual wrist + black head placeholder \\
Robot state & Measured dual-arm; EE pose for LOOK & Commanded joint state & Commanded joint state \\
Trainable parameters & LOOK, teacher, full action expert & Full-parameter fine-tuning & Cross-robot adaptation + fine-tuning \\
Training episodes & 1,400 & 1,400 & 1,400 \\
Updates / global batch & 5,250 / 256 & 5,250 / 256 & 5,250 / 256 \\
Action chunk length & 50 & 50 & 16 \\
Evaluation seeds & 10000--10099 & 10000--10099 & 10000--10099 \\
\bottomrule
\end{tabular*}
\end{table*}

The TAVIS-Hands initialization is the published \texttt{tavis-benchmark/pi0-tavis-hands-gr1t2} checkpoint, adapted to the RoboTwin robot-control interface. As shown in Table~\ref{app:tab:baseline_protocol}, its missing head-camera stream is represented by a black image, rather than substituted with privileged head RGB-D sensing. The plain $\pi_{0.5}$ baseline, by contrast, uses head RGB in addition to wrist observations, while POGD's deployed student uses wrist RGB only. The comparison controls the demonstration library, optimization-step count, global batch size, and test seeds, but does \emph{not} equate architecture, action horizon, observation interfaces, or pretrained training histories. Thus, results should be interpreted as comparisons of practical fine-tuned systems, not isolated architecture-matched ablations.

\subsection{Real-World Hardware, Data, and Adaptation}
\label{app:real_setup}

We evaluate on a dual-arm AgileX Piper platform, with six actuated joints and one gripper per arm. In the recorded real-world tasks, the left arm performs active observation and grasping while the right arm maintains its pose. The student receives left- and right-wrist RGB streams only. Wrist cameras are rigidly mounted to the end effectors and calibrated using the valid hand--eye calibration version recorded for each episode. The original wrist images are $640\times480$ and are aspect-ratio resized and padded to $224\times224$ as in simulation.

Two partially observable tasks are considered: Deep-Container Retrieval and Out-of-View Corner Grasping. We collect 100 real-world demonstrations per scenario and evaluate each method over 40 trials per scenario. Real-world trajectories are aligned from the original ROS bag recordings onto a 20\,Hz time grid (0.05\,s per sample). The four-sample observation history spans 0.15\,s; short-action supervision uses $\delta=1$ (0.05\,s). The manipulation chunk has 50 steps, or 2.5\,s of nominal labeled horizon, and the first three actions (0.15\,s nominal) are executed before replanning.

Real-world goal labels are constructed from the actual end-effector forward-kinematics pose at the manually annotated \texttt{observation\_ready} instant, not from a simulated viewpoint planner. Importantly, real-world \emph{training} still uses a privileged RGB-D teacher with a fixed head-camera RGB stream, aligned depth, camera calibration, and available approximate geometric information. POGD is fine-tuned from its simulation-pretrained student, with the teacher providing training-only observation-goal supervision. At deployment, all teacher inputs are removed and the active-observation policy uses only wrist RGB, robot proprioception, and the task instruction.

Real-world adaptation uses 1,000 updates in three stages (250 supervised, 500 progressive distillation, and 250 frozen-teacher refinement), using four GPUs, 64 samples per GPU, and global batch size 256. Robot action normalization quantiles are re-estimated from the real-world training set. The real-robot conversion uses \texttt{pi05\_adapt\_to\_pi=false}; it does not reuse the Trossen conversion. In the real-world comparison, the $\pi_{0.5}$ baseline is fine-tuned from the pretrained $\pi_{0.5}$ Base model, whereas POGD starts from the simulation-pretrained student.

\section{Additional Experimental Analyses}
\label{app:analysis}

\subsection{Non-Privileged Teacher Control}
\label{app:nonprivileged}

To isolate the effect of informative privileged inputs, we train a non-privileged teacher with the same RGB-D encoder, geometry encoder, 18-token representation, cross-attention mechanism, and goal head as the privileged teacher. All head RGB values are replaced by zero, depth values by one, camera intrinsics by fixed constructed values, head extrinsics by the identity transformation, and object/camera poses by zero translations and identity quaternions. These constants are identical across scenes, episodes, and time steps. Derived geometry and depth-validity masks are computed from these constants rather than true simulator signals.

The non-privileged teacher retains detached student wrist-token queries and student history features, so it can predict goals from deployable features but cannot acquire informative privileged scene observations. Both conditions use the same demonstration goal targets, knowledge-distillation objectives, training examples, and three-stage schedule. The teacher is trained during the first two stages and frozen during the third. This control tests whether useful privileged spatial inputs contribute beyond the additional teacher capacity and distillation supervision.

\subsection{Effect of Removing Active Observation}
\label{app:no_look}

In a No LOOK diagnostic, we bypass the observation controller and activate the \emph{same pretrained/fine-tuned manipulation expert} directly from initial wrist observations. The manipulation expert parameters remain unchanged, and no observation movement precedes TASK.

\begin{table}[t]
\centering
\caption{Effect of bypassing the LOOK phase. Task success rates (\%) over four RoboTwin scenarios.}
\label{app:tab:no_look}
\small
\setlength{\tabcolsep}{3pt}
\begin{tabular*}{\columnwidth}{@{\extracolsep{\fill}}lccccc@{}}
\toprule
Method & Cabinet & Barrier & Deep & OOV & Avg. \\
\midrule
No LOOK & 0 & 1 & 0 & 0 & 0.25 \\
POGD & \textbf{86} & \textbf{21} & \textbf{44} & \textbf{18} & \textbf{42.25} \\
\bottomrule
\end{tabular*}
\end{table}

Table~\ref{app:tab:no_look} shows a decline in average success from 42.25\% to 0.25\% when LOOK is removed. This diagnostic confirms the importance of observation within the \emph{trained two-stage system}. Because the unchanged manipulation expert is trained mainly on post-observation inputs, starting TASK directly from initial states also creates a distribution shift; this result does not isolate the benefit of active perception for independently retrained manipulation-only policies.

\subsection{Observation-Goal Prediction Accuracy}
\label{app:goal_accuracy}

We evaluate teacher and student observation-goal predictions on an independently collected held-out set of LOOK demonstrations that is disjoint from the 1,400 training episodes. The held-out set of LOOK demonstrations  consist of 50 episodes for each scenario. All models are evaluated on identical observation states against the same recorded planned observation-goal poses. Translation error is measured as the Euclidean position residual in centimeters, and rotation error as the $SO(3)$ geodesic angular error in degrees. Metrics are aggregated at the episode level and macro-averaged over the four simulation scenarios. This measures agreement with demonstrated goals, not global optimality of the candidate viewpoints.

\begin{table}[t]
\centering
\caption{Macro-averaged observation-goal prediction accuracy on held-out LOOK demonstrations; lower is better.}
\label{app:tab:goal_accuracy_avg}
\small
\setlength{\tabcolsep}{4pt}
\begin{tabular*}{\columnwidth}{@{\extracolsep{\fill}}lcc@{}}
\toprule
Model & Trans. (cm)$\downarrow$ & Rot. ($^\circ$)$\downarrow$ \\
\midrule
Student w/o KD & 2.07 & 9.11 \\
Student w/ Non-Priv. KD & 1.77 & 5.15 \\
Student w/ Priv. KD & \textbf{1.50} & \textbf{2.96} \\
\midrule
Non-Priv. Teacher & 1.85 & 4.64 \\
Priv. Teacher & 1.52 & 3.05 \\
\bottomrule
\end{tabular*}
\end{table}

\begin{table}[t]
\centering
\caption{Per-scenario goal errors on held-out LOOK demonstrations. Translation is in cm and rotation in degrees; lower is better.}
\label{app:tab:goal_accuracy_scenarios}
\small
\setlength{\tabcolsep}{2.5pt}
\renewcommand{\arraystretch}{1.06}
\begin{tabular*}{\columnwidth}{@{\extracolsep{\fill}}lcccc@{}}
\toprule
& \multicolumn{2}{c}{Cabinet} & \multicolumn{2}{c}{Barrier} \\
\cmidrule(lr){2-3}\cmidrule(lr){4-5}
Model & Trans. & Rot. & Trans. & Rot. \\
\midrule
Student w/o KD & 2.18 & 4.76 & 1.81 & 4.63 \\
Student w/ Non-Priv. KD & 1.79 & 4.27 & 1.68 & 3.21 \\
Student w/ Priv. KD & 1.54 & 3.54 & 1.50 & 2.12 \\
\midrule
Non-Priv. Teacher & 1.85 & 4.62 & 1.64 & 3.52 \\
Priv. Teacher & 1.61 & 3.66 & 1.43 & 2.32 \\
\bottomrule
\end{tabular*}
\vspace{5pt}
\begin{tabular*}{\columnwidth}{@{\extracolsep{\fill}}lcccc@{}}
\toprule
& \multicolumn{2}{c}{Deep Container} & \multicolumn{2}{c}{Out-of-View} \\
\cmidrule(lr){2-3}\cmidrule(lr){4-5}
Model & Trans. & Rot. & Trans. & Rot. \\
\midrule
Student w/o KD & 2.91 & 5.63 & 1.36 & 21.43 \\
Student w/ Non-Priv. KD & 2.48 & 4.31 & 1.13 & 8.81 \\
Student w/ Priv. KD & 2.13 & 3.71 & 0.84 & 2.47 \\
\midrule
Non-Priv. Teacher & 2.62 & 4.26 & 1.29 & 6.14 \\
Priv. Teacher & 2.11 & 3.77 & 0.92 & 2.44 \\
\bottomrule
\end{tabular*}
\end{table}

Students trained with privileged teacher distillation achieve lower average translation and rotation errors than both the student without KD and the student with non-privileged KD. The difference between the two teacher controls supports the role of spatially informative privileged inputs. 

\subsection{Observation and Manipulation Failure Analysis}
\label{app:failure_analysis}

We examine visibility and stable observation at the actual LOOK-to-TASK transition and classify unsuccessful trajectories into mutually exclusive failure stages. A trajectory is ``No Switch'' if the controller never enters TASK within the allowed observation/episode budget; ``Premature Failure'' if TASK begins without stable observation and manipulation fails; and ``TASK Failure'' if stable observation holds at the transition but subsequent manipulation fails. Visible@Switch and Stable@Switch are evaluated at transition time and are distinct from the peak-over-window Search Score in Eq.~\eqref{app:eq:search_score}.

\begin{table}[t]
\centering
\caption{LOOK-to-TASK observation status and mutually exclusive failure categories (\%). Visibility/stability are measured among switching episodes; failure rates are measured over all evaluation episodes.}
\label{app:tab:failure_analysis}
\small
\setlength{\tabcolsep}{1pt}
\renewcommand{\arraystretch}{1.10}
\begin{tabular*}{\columnwidth}{@{\extracolsep{\fill}}lccccc@{}}
\toprule
Scenario & \shortstack{Visible\\@Switch} & \shortstack{Stable\\@Switch} & \shortstack{No\\Switch} & \shortstack{Premature\\Failure} & \shortstack{TASK\\Failure} \\
\midrule
Cabinet & 100.00 & 72.00 & 0.00 & 3.00 & 11.00 \\
Barrier & 100.00 & 76.00 & 0.00 & 19.00 & 60.00 \\
Deep Container & 100.00 & 98.00 & 0.00 & 2.00 & 54.00 \\
Out-of-View & 100.00 & 78.00 & 0.00 & 16.00 & 66.00 \\
\midrule
Average & 100.00 & 81.00 & 0.00 & 10.00 & 47.75 \\
\bottomrule
\end{tabular*}
\end{table}

As shown in Table~\ref{app:tab:failure_analysis},
all evaluated POGD episodes enter TASK with
visible targets at the transition, and the
average Stable@Switch reaches 81.00\%.
Among unsuccessful episodes, only 17.32\%
are associated with premature transitions
without stable observation, whereas 82.68\%
fail during subsequent manipulation despite
having achieved stable observation.
This trend is particularly evident in
Deep-Container Retrieval, where Stable@Switch
reaches 98.00\%, yet 54.00\% of all episodes
fail during TASK.